\documentclass{article}
\usepackage{spconf,amsmath,graphicx,hyperref}

\usepackage{amssymb,amsfonts}
\usepackage{epstopdf}
\usepackage{xcolor}
\usepackage{subcaption}

\title{Blind Equalization for Underwater Acoustic Channels Using Bernoulli Sparse Variational Autoencoders}
\name{Kaixuan Cong$^{\star \dagger}$ \qquad Jun Tao$^{\star \dagger}$ \qquad  Yulin Wang$^{\star \dagger}$\thanks{This work was supported by the National Natural Science Foundation of China under Grant 62671151, Grant 62271138, and Grant 61871114, and the Fundamental Research Funds for the Central Universities under No. 2242026K30004 and No. 2242026K50001. Corresponding author: Jun Tao (E-mail: jtao@seu.edu.cn).}}
\address{$^\star$School of Information Science and Engineering, Southeast University, Nanjing, 210096, China\\
$^{\dagger}$Key Laboratory of Underwater Acoustic Signal Processing (Southeast University), \\ Ministry of Education, Nanjing 210096, China}

\begin{document}
\ninept
\maketitle
\begin{abstract}

Blind equalization for underwater acoustic (UWA) communications remains challenging in highly dispersive and low signal-to-noise ratio (SNR) channels. Motivated by the success of variational autoencoder (VAE) blind equalization in wireless communications, we propose a VAE equalizer tailored for UWA communications. It makes use of the sparse property of UWA channels by introducing Bernoulli-distributed channel-support variables into the physical generative model, and is named the Bernoulli sparse variational autoencoder (BS-VAE) equalizer. An analytically tractable evidence lower bound (ELBO) with a closed-form sparsity regularization term, is derived. It was employed to drive the training of the equalizer. 
Pool experimental results showed the proposed BS-VAE equalizer consistently outperforms conventional constant modulus algorithm (CMA) and existing VAE blind equalizers.

\end{abstract}

\begin{keywords}
Blind equalization, sparse channel modeling, variational inference, underwater acoustic communication.
\end{keywords}
\section{Introduction}
\label{sec:intro}

Blind equalization techniques enable symbol detection without pilot overhead, thereby improving spectral efficiency. Such techniques have found broad applications in wireless \cite{ahmed2019WirelessReview}, optical \cite{lauinger2022Optical}, and underwater acoustic (UWA) communication systems \cite{sun2020novel,liu2021l0,cong2026improved,jiang2020joint}. Among these, UWA channels are especially challenging due to severe multipath propagation and low SNR conditions \cite{stojanovic1994UWAchannel,preisig2007UWAchannel}.

The constant modulus algorithm (CMA) is a traditional blind equalization scheme, which trains an equalizer according to the constant modulus criterion \cite{godard1980self,yang2002multimodulus}. In UWA communications, Sun \emph{et al.} combined CMA with decision-directed least mean squares (LMS) mechanism for blind equalization \cite{sun2020novel}. Liu \emph{et al.} utilized the sparse nature of UWA channels by introducing an $l_0$-norm sparsity constraint into blind decision-feedback equalization \cite{liu2021l0}. Nevertheless, aforementioned methods tend to suffer slow convergence and phase ambiguity. 

Blind equalization can also be formulated as a statistical Bayesian inference problem. As exact inference is generally intractable, deterministic or stochastic approximate inferences are instead adopted. Deterministic methods, such as Expectation-Maximization (EM) \cite{dempster1977maximum}, have their computational complexity growing exponentially with the channel memory length. Therefore, they are infeasible for highly dispersive channels. Stochastic techniques like Markov chain Monte Carlo (MCMC) approximate the exact posterior via conditional sampling \cite{wang2001blind}.In \cite{cong2026improved}, an incremental MCMC blind equalizer has recently been proposed for highly-dispersive UWA channels. In \cite{jiang2020joint}, an MCMC blind equalizer with $l_1$-type sparsity-promoting channel prior was proposed for joint estimation over frequency-selective sparse multipath channels. Nevertheless, the inherently slow convergence of randomized sampling severely limits its deployment in real-time communications.

In addition to model-based methods, machine learning (ML) techniques have also been extensively investigated in blind equalization.
Typical methods include online deep neural networks (DNNs) \cite{chen2024fast} and reinforcement learning (RL) approaches like Deep Deterministic Policy Gradient (DDPG) \cite{fang2025blind}. Both are capable of achieving unsupervised blind equalisation. They generally lack rigorous statistical optimality and suffer from convergence instability though. To achieve unsupervised adaptation while maintaining Bayesian optimality, variational autoencoders (VAEs) have been integrated into the equalization framework \cite{lauinger2022Optical,caciularu2020unsupervised,nielsen2025blind}. By employing a parameterized inference network, VAEs transform an intractable discrete search work into a continuous optimization task. To the best of our knowledge, the VAE has not been explored in blind equalization over UWA channels.

In this paper, we propose a VAE-based blind equalizer tailored for UWA channels. As practical UWA channels typically exhibit a sparse structure \cite{berger2010sparse}, we explicitly adopt a Bernoulli-distributed sparse structural prior into the generative model. We analytically derive an Evidence Lower Bound (ELBO), which features a closed-form sparsity regularization term corresponding to the Bernoulli sparse prior. With the ELBO, variational probabilities are inferred iteratively via an CNN network and a decoder. The resulting scheme is named the Bernoulli sparse Variational Autoencoder (BS-VAE) blind equalizer. Extensive pool experimental results demonstrated that the proposed BS-VAE significantly outperforms conventional CMA and existing VAE-based blind equalizers.

\begin{figure*}
    \centering
    \includegraphics[width=0.8\linewidth]{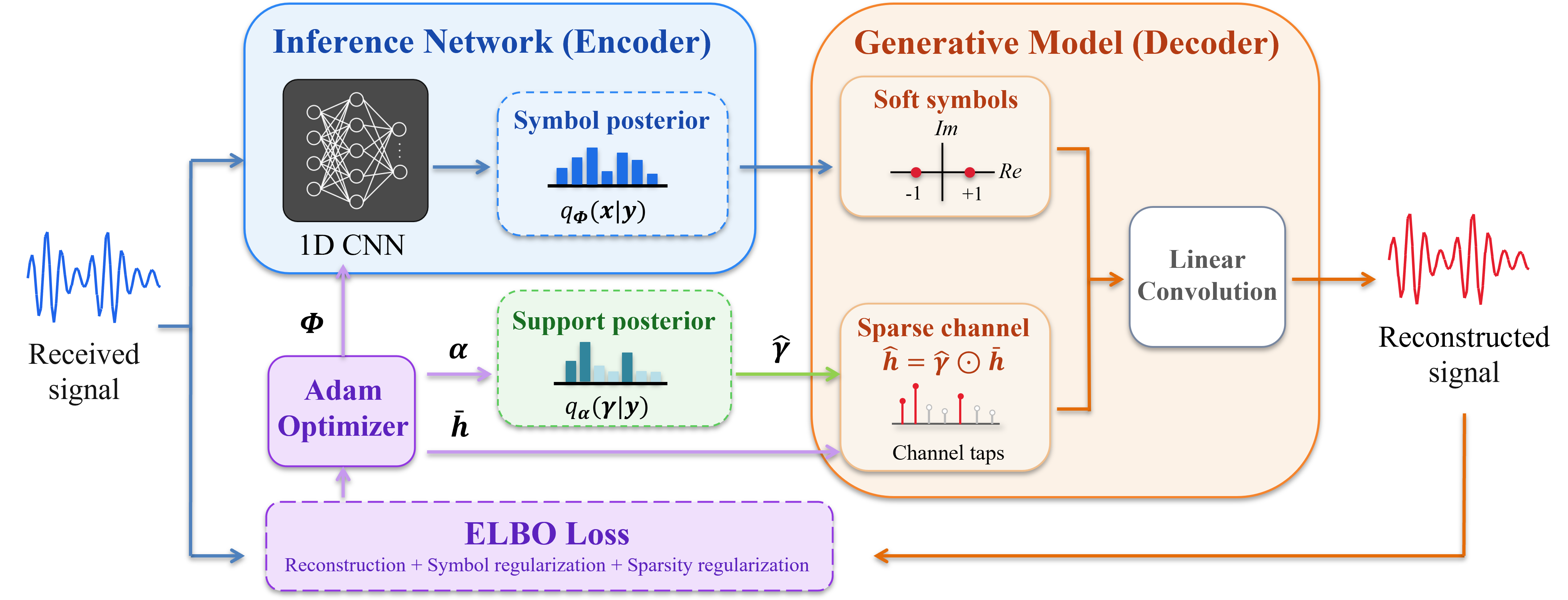}
    \caption{The block diagram of the BS-VAE blind equalizer.}
    \label{fig:overview}
\end{figure*}

The rest of this paper is organized as follows. Section \ref{sec:system_model} introduces the system model over sparse UWA channel. Section \ref{sec:proposed} details the proposed BS-VAE blind equalizer. Section \ref{sec:experiment} presents pool experimental results, and Section \ref{sec:conclusion} concludes the paper.

\section{System Model}
\label{sec:system_model}

Consider a single-carrier communication system over an $L$-tap UWA channel. The received sample at time index $n$ is modeled as
\begin{equation}\label{eq:system_model}
    y_n=\sum_{l=0}^{L-1} h_l x_{n-l}+v_n,\quad n=0,\ldots,N-1,
\end{equation}
where $N$ denotes the transmission block length, $h_l$ is the $l$-th channel tap, $x_n$ is the transmitted symbol drawn from a finite constellation set $\mathcal{S}$, and $v_n\sim\mathcal{CN}(0,\sigma^2)$ denotes additive white Gaussian noise. We define
$\boldsymbol{h}\triangleq[h_0,\ldots,h_{L-1}]^T\in\mathbb{C}^{L\times1}$,
$\boldsymbol{x}\triangleq[x_0,\ldots,x_{N-1}]^T\in\mathcal{S}^{N\times1}$,
and
$\boldsymbol{y}\triangleq[y_0,\ldots,y_{N-1}]^T\in\mathbb{C}^{N\times1}$.

Practical UWA multipath channels typically exhibit sparse property, with a small fraction of channel taps carrying significant energy. Such a property has been widely utilized. Take channel estimation under low-SNR conditions as an example. Exploiting the sparse structure of channel can mitigate spurious multipath components incurred by noise fluctuation. To explicitly model the sparse channel support, the CIR is decomposed as
\begin{equation}\label{eq:sparse_channel}
    \boldsymbol{h}=\boldsymbol{\gamma}\odot\bar{\boldsymbol{h}},
\end{equation}
where $\boldsymbol{\gamma}\in\{0,1\}^{L}$ is a binary channel-support mask with independent Bernoulli-distributed priors $p(\gamma_l=1)=\rho$, $\bar{\boldsymbol{h}}$ contains the complex channel-tap amplitudes, and $\odot$ denotes the Hadamard product.

Assuming that the transmitted symbols are independently and uniformly distributed over $\mathcal{S}$, we have
$p(\boldsymbol{x})=|\mathcal{S}|^{-N}$. Based on \eqref{eq:system_model} and \eqref{eq:sparse_channel}, the conditional likelihood is given by
\begin{equation}\label{eq:likelihood}
    p_{\boldsymbol{\Theta}}(\boldsymbol{y}|\boldsymbol{x},\boldsymbol{\gamma})
    =
    \frac{1}{(\pi\sigma^2)^N}
    \exp\left(
    -\frac{1}{\sigma^2}
    \left\|
    \boldsymbol{y}
    -
    (\boldsymbol{\gamma}\odot\bar{\boldsymbol{h}})\ast\boldsymbol{x}
    \right\|^2
    \right),
\end{equation}
where $\boldsymbol{\Theta}\triangleq\{\bar{\boldsymbol{h}},\sigma^2\}$ denotes the unknown generative parameters. 

Blind equalization aims to recover the transmitted symbols by inferring the posterior $p_{\boldsymbol{\Theta}}(\boldsymbol{x},\boldsymbol{\gamma}|\boldsymbol{y})$.
The unknown parameters $\boldsymbol{\Theta}$ can be estimated by maximizing the marginal likelihood as
\begin{equation}\label{eq:mle}
    \hat{\boldsymbol{\Theta}}_{\mathrm{MLE}}
    =
    \arg\max_{\boldsymbol{\Theta}}
    \ln p_{\boldsymbol{\Theta}}(\boldsymbol{y}),
\end{equation}
where
\begin{equation}\label{eq:evidence}
    \ln p_{\boldsymbol{\Theta}}(\boldsymbol{y})
    =
    \ln
    \sum_{\boldsymbol{x}}
    \sum_{\boldsymbol{\gamma}}
    p_{\boldsymbol{\Theta}}(\boldsymbol{y}|\boldsymbol{x},\boldsymbol{\gamma})
    p(\boldsymbol{x})p(\boldsymbol{\gamma}).
\end{equation}
which however requires prohibitively high computation thus is impractical. In the following section, they are estimated together with $\boldsymbol{x}$ and $\boldsymbol{\gamma}$ at acceptable complexity.

\section{The Proposed BS-VAE Blind Equalizer}
\label{sec:proposed}

As illustrated in Fig. \ref{fig:overview}, the BS-VAE equalizer consists of a CNN-based symbol inference network and a decoder. 
The CNN parameterizes the symbol posterior, while the channel-support probabilities and channel amplitudes are jointly optimized with the network parameters via Adam optimizer under the ELBO loss. The decoder reconstructs the received signal according to the physical convolution model.

\subsection{The ELBO}\label{sec:Variational} 

To avoid exhaustive exact posterior inference, we adopt a fully factorized mean-field variational distribution as follows
\begin{equation}
q(\boldsymbol{x},\boldsymbol{\gamma}|\boldsymbol{y})
=
q_{\boldsymbol{\Phi}}(\boldsymbol{x}|\boldsymbol{y})
q_{\boldsymbol{\alpha}}(\boldsymbol{\gamma}|\boldsymbol{y})
=
\prod_{n=0}^{N-1} q_{\boldsymbol{\Phi}}(x_n|\boldsymbol{y})
\prod_{l=0}^{L-1} q_{\boldsymbol{\alpha}}(\gamma_l|\boldsymbol{y}),
\end{equation}
where $q_{\boldsymbol{\Phi}}(\boldsymbol{x}|\boldsymbol{y})$ and
$q_{\boldsymbol{\alpha}}(\boldsymbol{\gamma}|\boldsymbol{y})$ approximate the posterior
distributions of the transmitted symbols and channel support, respectively.
The former is parameterized by the inference network, while the latter is
directly optimized as a set of variational parameters.

Rewriting the marginal likelihood in (\ref{eq:evidence}) as an expectation over
$q(\boldsymbol{x},\boldsymbol{\gamma}|\boldsymbol{y})$ and applying Jensen's inequality yields the following ELBO:
\begin{equation}\label{eq:elbo_org}
\begin{aligned}
\ln p_{\boldsymbol{\Theta}}(\boldsymbol{y})
&\geq
\mathbb{E}_{q_{\boldsymbol{\Phi}}q_{\boldsymbol{\alpha}}}
\left[
\ln
\frac{
p_{\boldsymbol{\Theta}}(\boldsymbol{y}|\boldsymbol{x},\boldsymbol{\gamma})
p(\boldsymbol{x})p(\boldsymbol{\gamma})
}{
q_{\boldsymbol{\Phi}}(\boldsymbol{x}|\boldsymbol{y})
q_{\boldsymbol{\alpha}}(\boldsymbol{\gamma}|\boldsymbol{y})
}
\right]\\
&\triangleq
\mathrm{ELBO}(\boldsymbol{\Phi},\boldsymbol{\alpha},
\boldsymbol{\Theta},\boldsymbol{y}).
\end{aligned}
\end{equation}

Similar to \cite{lauinger2022Optical,caciularu2020unsupervised}, minimizing the negative ELBO gives
\begin{equation}
\begin{aligned}
\mathcal{L}
=&
\underbrace{
D_{\mathrm{KL}}
\left(
q_{\boldsymbol{\Phi}}(\boldsymbol{x}|\boldsymbol{y})
\parallel p(\boldsymbol{x})
\right)
}_{\mathcal{A}_1:\ \mathrm{Symbol\ Regularization}}+
\underbrace{
D_{\mathrm{KL}}
\left(
q_{\boldsymbol{\alpha}}(\boldsymbol{\gamma}|\boldsymbol{y})
\parallel p(\boldsymbol{\gamma})
\right)
}_{\mathcal{A}_2:\ \mathrm{Sparsity\ Regularization}}
\\
&+
\underbrace{
\mathbb{E}_{q_{\boldsymbol{\Phi}}q_{\boldsymbol{\alpha}}}
\left[
-\ln p_{\boldsymbol{\Theta}}
(\boldsymbol{y}|\boldsymbol{x},\boldsymbol{\gamma})
\right]
}_{\mathcal{B}:\ \mathrm{Reconstruction}}.
\end{aligned}
\end{equation}
Here, $\mathcal{A}_1$ regularizes the inferred symbols toward their prior,
$\mathcal{A}_2$ imposes the Bernoulli sparse prior on the channel support,
and $\mathcal{B}$ enforces consistency between the inferred latent variables and the received observations.

For BPSK constellation, define
$q_{\boldsymbol{\Phi},n}
\triangleq q_{\boldsymbol{\Phi}}(x_n=+1|\boldsymbol{y})$.
Under the assumption of uniform symbol prior, $\mathcal{A}_1$ admits the following form
\begin{equation}\label{eq:a_term}
\mathcal{A}_1=-\mathcal{H}[q_{\boldsymbol{\Phi}}(\boldsymbol{x}|\boldsymbol{y})]
+N\ln 2,
\end{equation}
where $\mathcal{H}[\cdot]$ takes the entropy. The entropy suppresses premature overconfident symbol decisions during optimization.

Similarly, define $q_{\boldsymbol{\alpha},l}\triangleq q_{\boldsymbol{\alpha}}(\gamma_l=1|\boldsymbol{y})$. The Bernoulli prior on the channel support yields
\begin{equation}\label{eq:a2_term}
\mathcal{A}_2=\sum_{l=0}^{L-1}\left(q_{\boldsymbol{\alpha},l}\ln\frac{q_{\boldsymbol{\alpha},l}}{\rho}+(1-q_{\boldsymbol{\alpha},l})\ln\frac{1-q_{\boldsymbol{\alpha},l}}{1-\rho}\right).
\end{equation}

The reconstruction term $\mathcal{B}$ is computed as 
\begin{equation}
\mathcal{B}
=
N\ln(\pi\sigma^2)
+
\frac{1}{\sigma^2}
\underbrace{
\mathbb{E}_{q_{\boldsymbol{\Phi}}q_{\boldsymbol{\alpha}}}
\left[
\|\boldsymbol{y}-\boldsymbol{h}\ast\boldsymbol{x}\|^2
\right]
}_{\mathcal{C}:\ \mathrm{Expected\ Residual}} .
\end{equation}

Expanding the expected residual term $\mathcal{C}$ gives
\begin{equation}
\begin{aligned}
\mathcal{C}
=&
\|\boldsymbol{y}\|^2
-2\Re\{
\boldsymbol{y}^{H}
\underbrace{
\mathbb{E}_{q_{\boldsymbol{\Phi}}q_{\boldsymbol{\alpha}}}
[\boldsymbol{h}\ast\boldsymbol{x}]
}_{\mathcal{D}:\ \mathrm{Linear\ Term}}
\}
+
\underbrace{
\mathbb{E}_{q_{\boldsymbol{\Phi}}q_{\boldsymbol{\alpha}}}
\left[
\|\boldsymbol{h}\ast\boldsymbol{x}\|^2
\right]
}_{\mathcal{E}:\ \mathrm{Quadratic\ Term}} .
\end{aligned}
\end{equation}
where the term $\mathcal{D}$ can be evaluated as
\begin{equation}
\begin{aligned}
\mathcal{D} =\mathbb{E}_{q_{\boldsymbol{\Phi}} q_{\boldsymbol{\alpha}}}[\boldsymbol{h} \ast \boldsymbol{x}] = (\mathbb{E}_{q_{\boldsymbol{\alpha}}}[\boldsymbol{\gamma}] \odot \bar{\boldsymbol{h}}) * \mathbb{E}_{q_{\boldsymbol{\Phi}}}[\boldsymbol{x}].
\end{aligned}
\end{equation}
For BPSK symbols and Bernoulli support variables, their posterior means are given by $\mathbb{E}_{q_{\boldsymbol{\Phi }}}[\boldsymbol{x}] = 2\boldsymbol{q}_{\boldsymbol{\Phi }} - \boldsymbol{1}$ and $\mathbb{E}_{q_{\boldsymbol{\alpha}}}[\boldsymbol{\gamma}] = \boldsymbol{q}_{\boldsymbol{\alpha}}$, where $ \boldsymbol{q}_{\boldsymbol{\Phi }} \triangleq [q_{\boldsymbol{\Phi },0},\ldots,q_{\boldsymbol{\Phi },N-1}]^T$ and $ \boldsymbol{q}_{\boldsymbol{\alpha}}\triangleq [q_{\boldsymbol{\alpha},0},\ldots,q_{\boldsymbol{\alpha},L-1}]^T$.

The quadratic term $\mathcal{E}$ can be decomposed as
\begin{equation}\label{eq:var}
\mathcal{E}
=
\|\mathcal{D}\|^2
+
\sum_{l=0}^{L-1}
\left(
Nq_{\boldsymbol{\alpha},l}
-
\|
\mathbb{E}_{q_{\boldsymbol{\Phi}}}[\boldsymbol{x}]
\|^2
q_{\boldsymbol{\alpha},l}^{2}
\right)
|\bar h_l|^2 .
\end{equation}

The relationship in \eqref{eq:var} reveals a symbol-fidelity-dependent
regularization on the channel support. At the early stage of optimization,
when $\|\mathbb{E}_{q_{\boldsymbol{\Phi}}}[\boldsymbol{x}]\|^2\approx0$,
the variance contribution of the $l$-th tap approaches
$Nq_{\boldsymbol{\alpha},l}|\bar h_l|^2$.
This term discourages taps that
are insufficiently supported by the reconstruction gain.
As the symbol posterior becomes more reliable,
$\|\mathbb{E}_{q_{\boldsymbol{\Phi}}}[\boldsymbol{x}]\|^2$
approaches $N$, and the corresponding term evolves toward
$Nq_{\boldsymbol{\alpha},l}(1-q_{\boldsymbol{\alpha},l})|\bar h_l|^2$,
which favors polarized support probabilities.
Hence, the ELBO naturally combines the Bernoulli sparsity prior with a confidence-adaptive support-selection behavior.

The loss function in (8) is finally formulated as
\begin{equation}\label{Loss_function_2}
    \mathcal{L}= -\mathcal{H}[ q_{\boldsymbol{\Phi }} (\boldsymbol{x}|\boldsymbol{y} )]
    +\mathcal{A}_2
    +N\ln(2\pi\cdot\sigma^2)
    +\frac{1}{\sigma^2}\mathcal{C}.
\end{equation}
By solving ${\partial \mathcal{L}}/{\partial\sigma^2}=0$ yields an estimation of noise power as
\begin{equation}
    \hat{\sigma}^2 = \mathcal{C}/N.
\end{equation}
Substituting $\hat{\sigma}^2$ into \eqref{Loss_function_2} and ignoring constants leads to
\begin{equation}\label{Loss_function}
\tilde{\mathcal{L}}
=
-\mathcal{H}[q_{\boldsymbol{\Phi}}(\boldsymbol{x}|\boldsymbol{y})]
+\mathcal{A}_2
+N\ln\mathcal{C}.
\end{equation}

\subsection{The BS-VAE Equalizer}
 
The BS-VAE equalizer is optimized directly on the received signal without requiring labeled transmitted symbols or a separate offline training stage. The received samples are divided into mini-batches of length $N_B$, and the inference network estimates the symbol posterior for each mini-batch. The ELBO loss $\tilde{\mathcal{L}}$ derived in above section is then used to jointly update $\boldsymbol{\Phi}$, $\bar{\boldsymbol{h}}$, and $\boldsymbol{\alpha}$ using the Adam optimizer.

The CNN with two one-dimensional convolutional layers \cite{lauinger2022Optical} then estimates posterior symbol probabilities $q_{\boldsymbol{\Phi}}(\boldsymbol{x}|\boldsymbol{y})$. The generative decoder is directly constructed from the physical channel model with $\boldsymbol{\Theta}=\{\bar{\boldsymbol{h}},\sigma^2\}$ as the generative parameters. 
After convergence, the transmitted symbols are recovered by
\begin{equation}
    \hat{\boldsymbol{x}}_{out}=\operatorname{sign}(2\boldsymbol{q}_{\boldsymbol{\Phi}}-\boldsymbol{1}),
\end{equation}
while the binary channel-support estimate is obtained as
\begin{equation}
    \hat{\boldsymbol{\gamma}}_{out}
    =
    \mathbb{I}
    (\boldsymbol{q}_{\boldsymbol{\alpha}}\geq 0.5),
\end{equation}
where $\mathbb{I}$ is the indicator function.
The corresponding sparse channel estimate is then obtained as
\begin{equation}
    \hat{\boldsymbol{h}}_{out}=\hat{\boldsymbol{\gamma}}_{out}\odot\bar{\boldsymbol{h}}.
\end{equation}

\section{Experimental Results}
\label{sec:experiment}

Pool experiments were conducted at Southeast University, Nanjing, China. The size of the pool is 15 m $\times$ 12 m $\times$ 7 m. The distance between the transmitter with single transducer and the receiver with a six-element uniform linear array (ULA), was 5.6 m. The carrier frequency and bandwidth were 6 kHz and 4 kHz, respectively. Each transmission burst contained 20 frames and each frame carried 1024 BPSK symbols.

\begin{figure}
    \centering
    \includegraphics[width=0.9\linewidth]{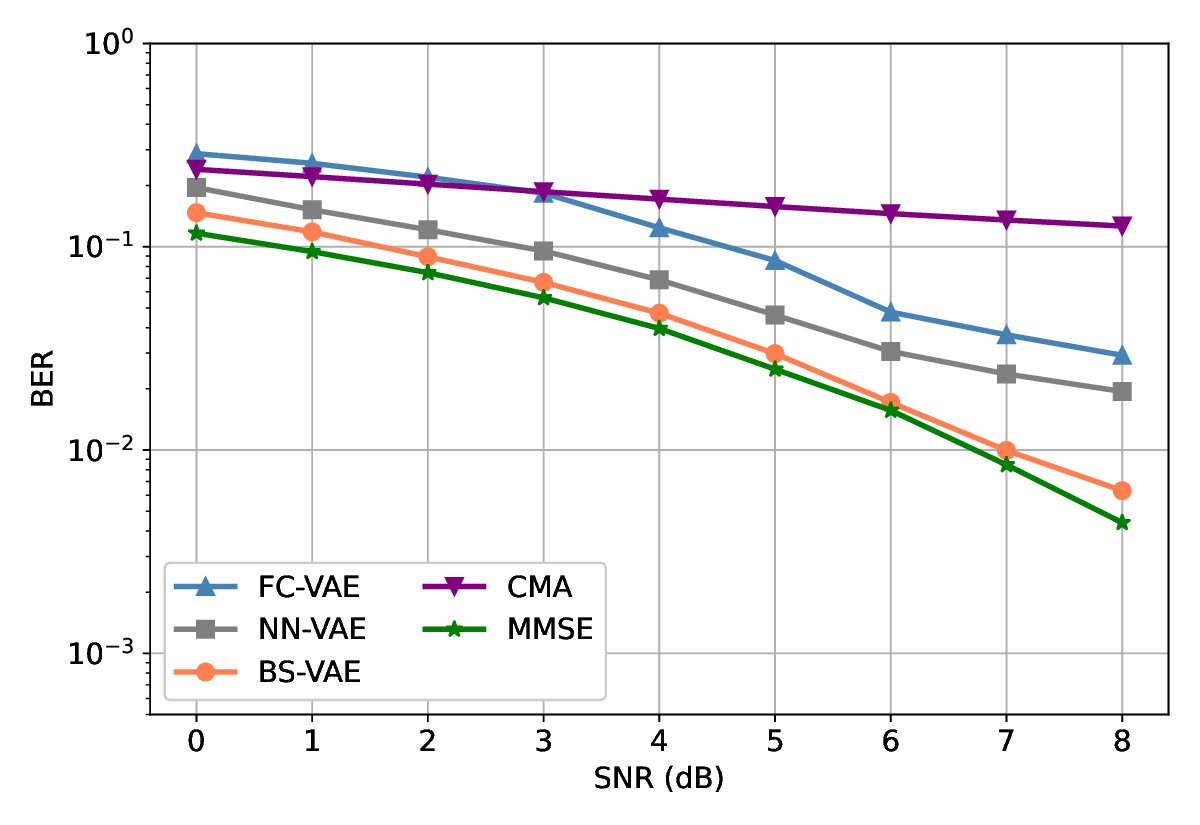}
    \caption{BER performance comparison.}
    \label{fig:BER}
\end{figure}

Except for the proposed BS-VAE equalizer, four existing solutions were also included for comparison: (i) The classical CMA blind equalizer \cite{godard1980self}; (ii) The FC-VAE blind equalizer \cite{caciularu2020unsupervised}; (iii) The NN-VAE blind equalizer \cite{lauinger2022Optical}; and (iv) the non-blind pilot-aided MMSE equalizer \cite{tao2010channel}. The FC-VAE and NN-VAE blind equalizers share a conventional ELBO loss without accounting for structural sparsity priors, while employ different inference networks: a fully connected network for FC-VAE equalizer versus a CNN in NN-VAE equalizer.

Fig. \ref{fig:BER} illustrates the BER performance comparison, where the BER is calculated following the method in \cite{lauinger2022Optical,caciularu2020unsupervised}. Each point was obtained by averaging over 120 frames. Different SNR levels are generated by adding artificial noise to the original received signal. Clearly, the CMA equalizer exhibits poorest performance. As for the existing VAE-based blind equalizer, the NN-VAE equalizer achieved lower BER than the FC-VAE equalizer, in light of its convolutional network architecture.

The proposed BS-VAE equalizer consistently outperforms all other blind equalizers and approaches that of the reference MMSE non-blind equalizer, attributed to explicit use of the channel sparsity.

\begin{figure}
    \centering
    \includegraphics[width=\linewidth]{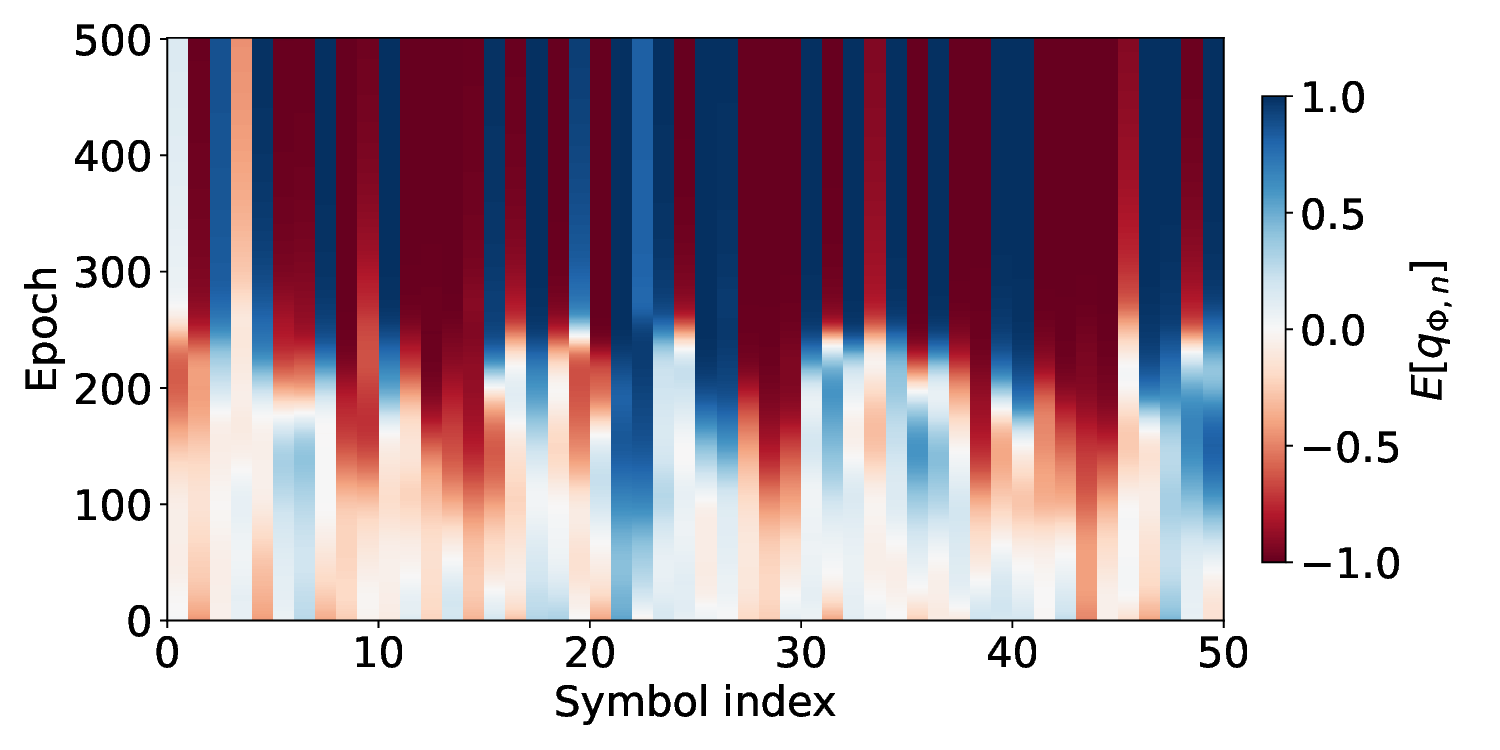}
    \caption{Evolution of the posterior symbol means over training period.}
    \label{fig:symbol_evolution}
\end{figure}

\begin{figure}
    \centering
    \begin{subfigure}[b]{0.52\textwidth}
        \centering
        \includegraphics[width=\linewidth]{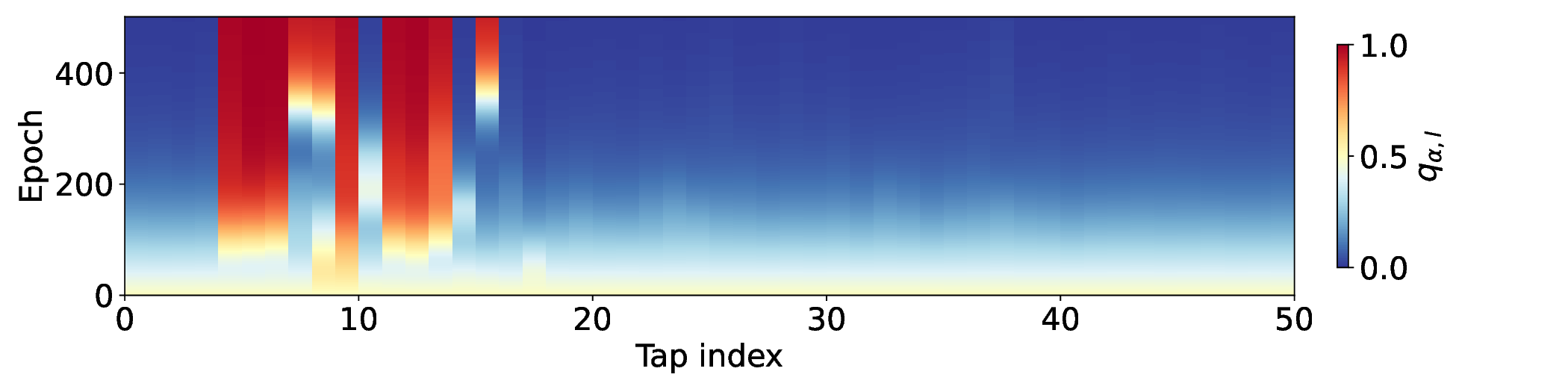}
        \caption{}
        \label{fig:mask}
    \end{subfigure}
    \begin{subfigure}[b]{0.52\textwidth}
        \centering
        \includegraphics[width=\linewidth]{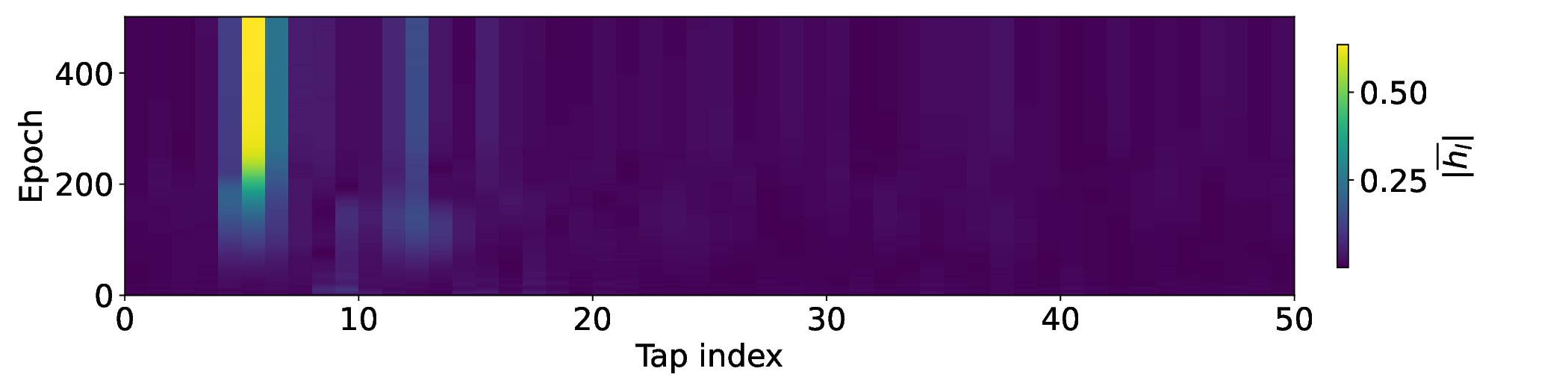}
        \caption{}
        \label{fig:chmag}
    \end{subfigure}
    \begin{subfigure}[b]{0.52\textwidth}
        \centering
        \includegraphics[width=\linewidth]{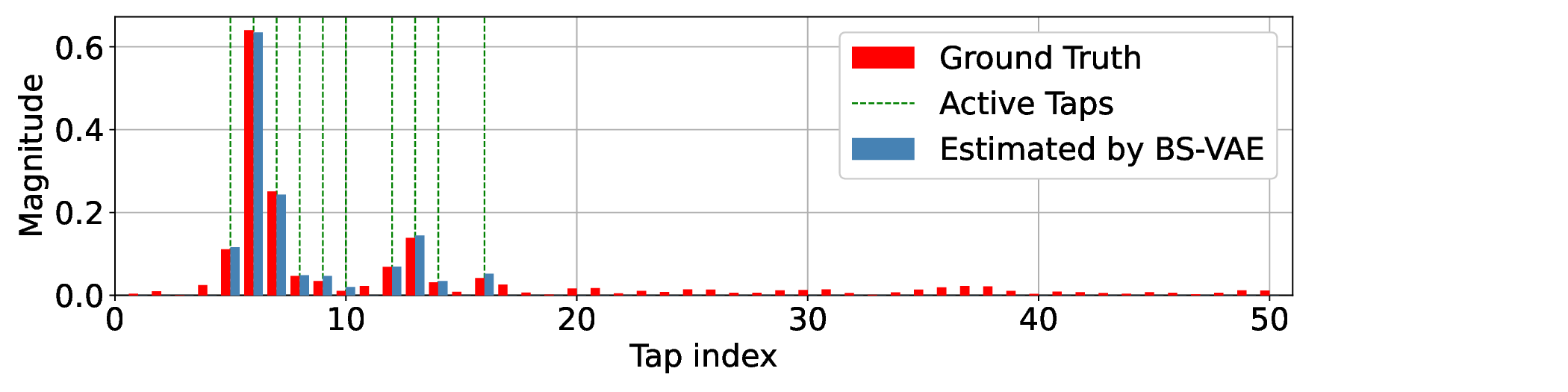}
        \caption{}
        \label{fig:compare}
    \end{subfigure}

    \caption{Evolution of channel estimation over training period. (a) Sparsity channel-support mask; (b) Channel magnitude; (c) Comparison between estimated and ground-truth channels.}
    \label{fig:channel_evolution}
\end{figure}

Next, we examine the training dynamics of the BS-VAE equalizer at an SNR of $8$ dB in terms of the inferred symbols and channel parameters as shown in Figs.~\ref{fig:symbol_evolution} and \ref{fig:channel_evolution}, respectively. From Fig.~\ref{fig:symbol_evolution}, the posterior symbol means are initially concentrated around zero, indicating uncertain decisions, and progressively approach the BPSK states of $-1$ and $+1$.

We continue to discuss the evolution of channel related parameters.
In Fig.~\ref{fig:mask}, the mask probabilities start to separate into active and inactive groups at an early stage and become increasingly binarized as training proceeds. Meanwhile, Fig.~\ref{fig:chmag} shows that the magnitudes of the retained taps continue to be refined after the dominant mask pattern has emerged. Consequently, the final estimate at the end of training stage in Fig.~\ref{fig:compare} captures the dominant path arrivals while suppressing weak spurious components. It is noted the ground truth channel was obtained via a non-blind pilot-based MMSE channel estimation. 
These evolution behaviors are consistent with the adaptive mechanism revealed by \eqref{eq:var}.

\section{Conclusion}
\label{sec:conclusion}

This paper proposed a Bernoulli sparse variational autoencoder (BS-VAE) for blind equalization of sparse UWA channels. By incorporating a Bernoulli-distributed mask prior into the physical generative model, an analytically tractable ELBO with a closed-form sparse regularization term was derived, to drive the updating of the equalizer. 
Experimental results on real pool trial indicate that BS-VAE blind equalizer consistently outperforms CMA and existing VAE-based blind equalizers.

\bibliographystyle{IEEEbib}
\bibliography{ref}

\end{document}